\ifdefined\pdfminorversion\pdfminorversion=7\relax\fi
\documentclass[journal]{IEEEtran}

\usepackage{graphicx}
\usepackage{amsmath,amssymb}
\usepackage{cite}
\usepackage{booktabs}
\usepackage{array}
\usepackage{pifont}
\usepackage[caption=false,font=footnotesize]{subfig}
\usepackage{url}
\usepackage{microtype}
\usepackage[hidelinks]{hyperref}
\hypersetup{
  pdftitle={UAVTrack-110k: A Benchmark and Alignment-Tolerant Framework for Misaligned RGB-T Anti-UAV Tracking},
  pdfauthor={Menghao Hu, Shanheng Liu, Haowei Sun, Yufeng Wang, Shenghui Huang, Xiaoshan Yang, Ke Chen, Changsheng Xu, Ke Lu, Yaowei Wang}
}

\newcolumntype{R}[1]{>{\raggedright\arraybackslash}m{#1}}
\newcolumntype{M}[1]{>{\centering\arraybackslash}m{#1}}
\newcommand{\cmark}{\ding{51}}
\newcommand{\na}{--}
\newcommand{\best}[1]{\textbf{#1}}
\newcommand{\second}[1]{\underline{#1}}

\begin{document}

\title{UAVTrack-110k: A Benchmark and Alignment-Tolerant Framework for Misaligned RGB-T Anti-UAV Tracking}

\author{Menghao~Hu,
        Shanheng~Liu,
        Haowei~Sun,
        Yufeng~Wang,
        Shenghui~Huang,
        Xiaoshan~Yang,
        Ke~Chen,
        Changsheng~Xu, \IEEEmembership{Fellow,~IEEE},
        Ke~Lu
        and Yaowei~Wang,~\IEEEmembership{Member,~IEEE}%
\thanks{Menghao Hu and Ke Chen are with Peng Cheng Laboratory, Shenzhen 518066, China (e-mail: humh01@pcl.ac.cn, chenk02@pcl.ac.cn).}%
\thanks{Shanheng Liu, Haowei Sun, Yufeng Wang, and Shenghui Huang are with the School of Computer Science and Engineering, South China University of Technology, Guangzhou 510006, China (e-mail: 202430451075@mail.scut.edu.cn, sunhoward1105@gmail.com, yufeng6568@gmail.com, ftshhuang@mail.scut.edu.cn).}%
\thanks{Xiaoshan Yang and Changsheng Xu are with the State Key Laboratory of Multimodal Artificial Intelligence Systems, Institute of Automation, Chinese Academy of Sciences, Beijing 100190, China; Peng Cheng Laboratory, Shenzhen 518066, China; and the School of Artificial Intelligence, University of Chinese Academy of Sciences, Beijing 100049, China (e-mail: xiaoshan.yang@nlpr.ia.ac.cn, csxu@nlpr.ia.ac.cn).}%
\thanks{Ke Lu is with Peng Cheng Laboratory, Shenzhen 518066, China, and also with the School of Artificial Intelligence, University of Chinese Academy of Sciences, Beijing 100049, China (e-mail: luk@ucas.ac.cn).}%
\thanks{Yaowei Wang is with Peng Cheng Laboratory, Shenzhen 518066, China, and also with the School of Computer Science and Technology, Harbin Institute of Technology, Shenzhen 518055, China (e-mail: wangyw@pcl.ac.cn).}%
\thanks{Ke Lu and Yaowei Wang are the corresponding authors.}}

\markboth{}{}

\vspace{-4ex}
\maketitle

\begin{abstract}

RGB and thermal infrared (TIR) sensing is attractive for anti-unmanned aerial vehicle (anti-UAV) tracking, yet dual-sensor systems rarely provide pixel-aligned observations.
Tiny targets, cluttered low-altitude backgrounds, modality-specific degradation, and cross-modal spatial mismatch make direct fusion unreliable.
We introduce UAVTrack-110k, a fixed-ground RGB-T anti-UAV benchmark with 252 synchronized sequence pairs and 113,422 paired frames.
It preserves sensor-produced mismatch, independently annotates RGB and TIR targets, and supports RGB-only, TIR-only, and RGB-T evaluation in either native output domain.
We propose SGUAF-Track, a direction-specific primary--auxiliary framework.
A task-driven saliency gate suppresses harmful responses, while local cross-attention retrieves  auxiliary cues without dense registration or frame-wise offset supervision.
On UAVTrack-110k, SGUAF-Track improves mean state accuracy (mSA) from 0.716 to 0.741 for RGB output and from 0.631 to 0.674 for TIR output.
Native-domain comparisons and output-domain assessments show that fixed first-frame and ground-truth-assisted affine mappings cannot replace native optimization. 
When independently trained and evaluated on the Anti-UAV benchmark,
SGUAF-Track achieves mSA scores of 0.741
and 0.711 for RGB and TIR output, respectively.
Paired significance tests, bidirectional ablations, scene-wise analyses, and complexity measurements further validate the task formulation and framework. 
The benchmark and code will be released.

\end{abstract}


\begin{figure}[t]
  \centering
  \includegraphics[width=\linewidth]{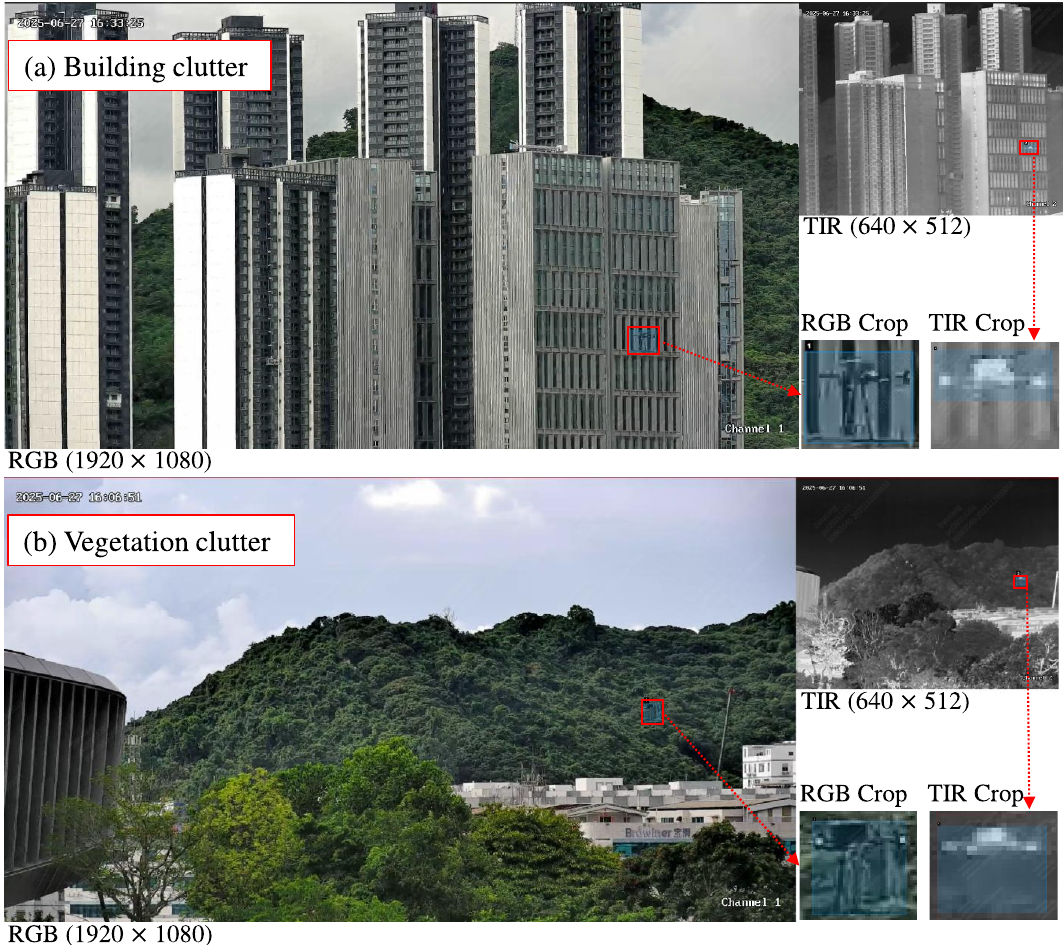}
  \caption{Representative RGB-T anti-UAV tracking examples in cluttered low-altitude scenes. Tiny targets, complex backgrounds, and non-negligible RGB-T mismatch make direct cross-modal feature fusion unreliable, highlighting the need for correspondence-tolerant cross-modal interaction.}
  \label{fig:motivation}
\end{figure}

\section{Introduction}
\label{sec:introduction}
Unmanned aerial vehicles (UAVs) are increasingly used in civilian and industrial applications, which has intensified the demand for reliable anti-UAV perception in low-altitude environments~\cite{he2025ubiquitous,wang2024cross}.
Once detected, UAVs must be continuously tracked despite tiny
targets, weak appearance, rapid motion, disappearance, and clutter.

RGB and TIR observations provide complementary evidence:
RGB offers richer texture under favorable illumination, whereas TIR remains informative in low light or weak visibility.
However, most RGB-T trackers assume approximately co-located targets in
the two modalities~\cite{DBLP:journals/tip/ZhangJZH24,DBLP:journals/pami/LiPHWWZSL25}, which is fragile in practical dual-sensor systems where viewpoint, baseline, resolution, and calibration differences introduce structured cross-modal mismatch. For a tiny UAV, even modest offset may replace target evidence with background texture during point-wise fusion.
As illustrated in Fig.~\ref{fig:motivation},  cluttered low-altitude scenes and naturally occurring 
RGB-T spatial mismatch jointly make direct point-wise fusion
unreliable.

To this end, we introduce UAVTrack-110k, a fixed-ground paired RGB-T anti-UAV tracking benchmark under natural spatial mismatch. 
It contains 252 synchronized sequence pairs and 113,422 paired frames from cluttered low-altitude scenes, with independent RGB and TIR target annotations that enable object-level mismatch analysis and evaluation in either modality's coordinate domain. 
Dense pixel-wise correspondence is not provided, as viewpoint differences,
depth variation, occlusion, and modality-specific visibility cannot
be represented by a single global transformation. The annotations
define native RGB and TIR output domains with modality-specific
localization and visibility states, rather than interchangeable
coordinate systems under a fixed mapping.

We further introduce SGUAF-Track, a primary-guided cross-modal enhancement framework for misaligned RGB-T anti-UAV tracking. The framework can be instantiated in either direction: RGB or TIR serves as the primary stream that defines the output coordinate domain, while the other modality provides auxiliary evidence. To avoid unreliable point-wise fusion, the Saliency Gate Module (SGM) predicts task-driven spatial gates for both streams, and Local Cross-Attention (LCA) retrieves auxiliary cues from a compact neighborhood around each primary location. 
The retrieved auxiliary evidence is injected through a residual enhancement path with a zero-initialized output projection, so the auxiliary residual starts from zero and is learned progressively.

The main contributions are summarized as follows:
\begin{itemize}
  \item We introduce UAVTrack-110k, a fixed-ground paired RGB-T anti-UAV tracking benchmark collected in real low-altitude scenes. It preserves natural cross-modal spatial mismatch, provides independent RGB/TIR annotations, and supports unified RGB-only, TIR-only, and RGB-T evaluation protocols.

  \item We propose SGUAF-Track, a primary-guided cross-modal enhancement framework for misaligned RGB-T tracking. It combines task-driven spatial gating, locally constrained cross-modal retrieval, and zero-initialized residual enhancement to exploit auxiliary cues without explicit registration or frame-wise offset supervision.

    \item We conduct controlled and native-output-domain benchmark-adapted
    evaluations in both directions. Output-domain diagnostics
    show that fixed first-frame and ground-truth-assisted global affine mappings do not match native output-domain optimization; paired significance tests,
    bidirectional ablations, scene-wise analyses, complexity
    evaluation, and Anti-UAV validation further support the
    formulation.
  
\end{itemize}

\section{Related Work}
\label{sec:related}

\subsection{Anti-UAV, UAV, and Unaligned RGB-T Benchmarks}

Existing anti-UAV benchmarks cover RGB-only, TIR-only, paired RGB-T, and
broader multisensor settings~\cite{svanstrom2021realtime,jiang2021antiuav,DBLP:journals/tits/ZhaoZLW22,zhu2023evidential,huang2024antiuav410,xie2025cst,yuan2024mmaud,ying2025rgbttiny,xu2025mmuav}.
Recent unaligned
RGB-T tracking benchmarks such as LUART~\cite{xiao2026luart} and MUART244~\cite{jin2026pmatrack} further consider natural cross-modal mismatch.
However, their acquisition settings differ from our
fixed-ground  paired RGB-T anti-UAV  scenario.

UAVTrack-110k is therefore positioned as a complementary benchmark
rather than the first general unaligned RGB-T tracking dataset. It is
dedicated to fixed-ground single-object anti-UAV tracking, where the
tracked target is a small UAV observed by a stationary dual-sensor
installation. The benchmark preserves naturally observed cross-modal
mismatch, independently annotates RGB and TIR targets, and supports
unified RGB-only, TIR-only, and RGB-T evaluation protocols. The main
differences from representative datasets are summarized in
Table~\ref{tab:g2u_tracking_datasets}.
\vspace{-2ex}

\subsection{RGB-T Tracking and Misalignment-Robust Fusion}
RGB-T tracking has been studied through challenge-aware modeling, cross-modal interaction, hierarchical feature aggregation,
and attention-based fusion
~\cite{li2020challenge,wang2020cross,
xu2021multimodal,feng2023learning}. 
Recent approaches further
explore transformer fusion, prompt adaptation, distillation,
temporal modeling, and quality-aware multimodal interaction~\cite{zhu2023visual,zhang2023efficient,wang2024temporal,hou2024sdstrack,fmtrack2025,qstnet2026,tumfnet2025}.
TIR-specific trackers also investigate discriminative
representation learning through multi-level similarity and
dual-level feature modeling~\cite{liu2020learning,liu2022learning}.
These methods improve robustness to modality degradation, but
natural spatial mismatch is rarely treated as the primary
evaluation factor.

To reduce dependence on strict point-wise correspondence, recent
studies investigate misaligned multispectral detection, weakly aligned
RGB-T learning, alignment-free tracking, and misalignment-aware
salient-object detection~\cite{he2023multispectral,
chen2024weakly,DBLP:journals/tiv/SongXWJYM24,
wang2025alignment,DBLP:journals/ijon/LiuLZSZX25}.
More recently, Xiao et al.~\cite{xiao2026luart} estimate cross-modal
shifts at multiple scales and combine explicit alignment with
multimodal fusion for UAV-captured unaligned RGB-T tracking.
PMATrack~\cite{jin2026pmatrack} progressively estimates center
offsets, scale transformations, and residual geometric corrections,
while dynamically selecting alignment cues according to scene
difficulty. CADTrack~\cite{li2026cadtrack} employs contextual
aggregation, deformable sampling, and temporal propagation to
mitigate spatial misalignment and localization drift.

These studies demonstrate the growing importance of unaligned RGB-T
tracking. In contrast to methods that explicitly estimate geometric
transformations or deformable offsets, SGUAF-Track does not predict a
frame-wise alignment model. It treats auxiliary features as spatially
uncertain evidence and retrieves relevant cues within a constrained
local neighborhood. Moreover, our target setting is fixed-ground
anti-UAV tracking, where tiny UAVs, cluttered low-altitude
backgrounds, and modality-specific visibility changes make
unrestricted cross-modal interaction particularly unreliable.

\section{UAVTrack-110k Benchmark}
\label{sec:benchmark}
\subsection{Acquisition, Annotation, and Scope}
UAVTrack-110k was collected using an HP-DMS15 rooftop electro-optical platform equipped with a visible-light camera and an uncooled long-wave infrared sensor. The RGB and TIR streams are hardware-synchronized, with resolutions of $1920\!\times\!1080$ and $640\!\times\!512$, respectively. We retain the cross-modal spatial mismatch observed during acquisition and do not enforce post-hoc pixel-level registration. All sequences were captured with one fixed rig; thus, the benchmark focuses on scene-, depth-, and target-dependent projection variation rather than cross-rig generalization.

The dataset covers five representative low-altitude scenarios: Buildings, Vegetation, Power Lines, Near-Ground Clutter, and Clouds.
It contains two UAV platforms, DJI Matrice 350 RTK and DJI Matrice 4E.
After data screening and temporal segmentation, UAVTrack-110k consists of 252 synchronized RGB-T sequence pairs and 113,422 paired frames.
The training split contains 202 sequence pairs (92,912 frame pairs) and the test split contains 50 sequence pairs (20,510 frame pairs).
The test split contains 11 Buildings, 13 Clouds, 7 Power Lines, 6 Near-Ground Clutter, and 13 Vegetation sequences.

Each frame in which the target is visible is annotated independently with an axis-aligned bounding box in RGB and TIR.
Frames in which the target is absent or unidentifiable are assigned a modality-specific absence flag.
Annotations are quality-controlled for temporal stability and cross-modal consistency without forcing RGB/TIR boxes to coincide.
These annotations enable object-level cross-modal mismatch analysis, but do not constitute dense registration labels because viewpoint variation, depth differences, and occlusion cannot be described by a single global transformation.

\begin{table*}[t]
\centering
\caption{Comparison of representative UAV/anti-UAV and unaligned
RGB-T tracking datasets. The last column highlights differences from
our fixed-ground paired RGB-T anti-UAV setting.}
\vspace{-1.5ex}
\label{tab:g2u_tracking_datasets}

\footnotesize
\setlength{\tabcolsep}{2.7pt}
\renewcommand{\arraystretch}{1.05}

\begin{tabular}{@{}
R{2.45cm}
M{0.70cm}
M{1.58cm}
M{3.25cm}
R{9.05cm}
@{}}
\toprule

\multicolumn{1}{c}{\textbf{Dataset}} &
\textbf{Year} &
\textbf{Sensors} &
\textbf{Size} &
\multicolumn{1}{c}{\textbf{Relation to the Studied Setting}} \\

\midrule

Halmstad Drone~\cite{svanstrom2021realtime}
&
2021
&
\shortstack{RGB+TIR\\+Audio}
&
\shortstack{650 videos\\203K frames}
&
Multisensor drone detection/tracking; not paired RGB-T single-object tracking. \\

Anti-UAV~\cite{jiang2021antiuav}
&
2021
&
RGB+TIR
&
\shortstack{318 paired seq.\\585.9K boxes}
&
Large unaligned paired RGB-T anti-UAV benchmark with official single- and multi-modal protocols; natural mismatch is not quantitatively characterized as its primary benchmark dimension. \\

DUT Anti-UAV~\cite{DBLP:journals/tits/ZhaoZLW22}
&
2022
&
RGB
&
\shortstack{20 track seq.\\10K det. images}
&
RGB-only anti-UAV detection/tracking with a limited tracking subset. \\

AntiUAV600~\cite{zhu2023evidential}
&
2023
&
TIR
&
\shortstack{600 seq.\\723K frames}
&
Thermal anti-UAV detection--tracking benchmark; TIR only. \\

Anti-UAV410~\cite{huang2024antiuav410}
&
2024
&
TIR
&
\shortstack{410 seq.\\438K boxes}
&
Wild-scene tiny-UAV tracking benchmark; TIR only. \\

MMAUD~\cite{yuan2024mmaud}
&
2024
&
\shortstack{RGB+Audio\\+Radar\\+LiDAR}
&
\shortstack{50 seq.\\45K frames}
&
Rich multisensor anti-UAV data; not paired RGB-T single-object tracking. \\

RGBT-Tiny~\cite{ying2025rgbttiny}
&
2025
&
RGB+TIR
&
\shortstack{115 seq.\\93K frames}
&
Paired RGB-T tiny-object data with identities; not fixed-ground anti-UAV tracking. \\

MM-UAV~\cite{xu2025mmuav}
&
2025
&
\shortstack{RGB+TIR\\+Event}
&
\shortstack{1,321 seq.\\2.8M frames}
&
Tri-modal multi-UAV tracking with a different platform and task definition. \\

CST Anti-UAV~\cite{xie2025cst}
&
2025
&
TIR
&
\shortstack{220 seq.\\240K+ boxes}
&
Tiny-UAV tracking in complex thermal scenes; TIR only. \\

LUART~\cite{xiao2026luart}
&
2026
&
RGB+TIR
&
\shortstack{1,453 paired seq.\\1.02M dual-modal frames}
&
UAV-captured unaligned RGB-T tracking for 42 general object categories; unlike our fixed-ground setting. \\

MUART244~\cite{jin2026pmatrack}
&
2026
&
RGB+TIR
&
\shortstack{244 paired seq.\\205K image pairs}
&
Multi-platform unaligned RGB-T tracking with 143 ground-view and 101 aerial-view sequences; not dedicated anti-UAV tracking. \\

\midrule

\textbf{UAVTrack-110k (Ours)}
&
\textbf{--}
&
\textbf{RGB+TIR}
&
\shortstack{\textbf{252 paired seq.}\\
            \textbf{113,422 paired frames}}
&
\textbf{Fixed-ground paired RGB-T anti-UAV tracking with tiny targets, natural mismatch, independent RGB/TIR boxes, and unified protocols.} \\

\bottomrule
\end{tabular}
\vspace{-4ex}
\end{table*}

\begin{figure}[t]
  \centering
  \includegraphics[width=\linewidth]{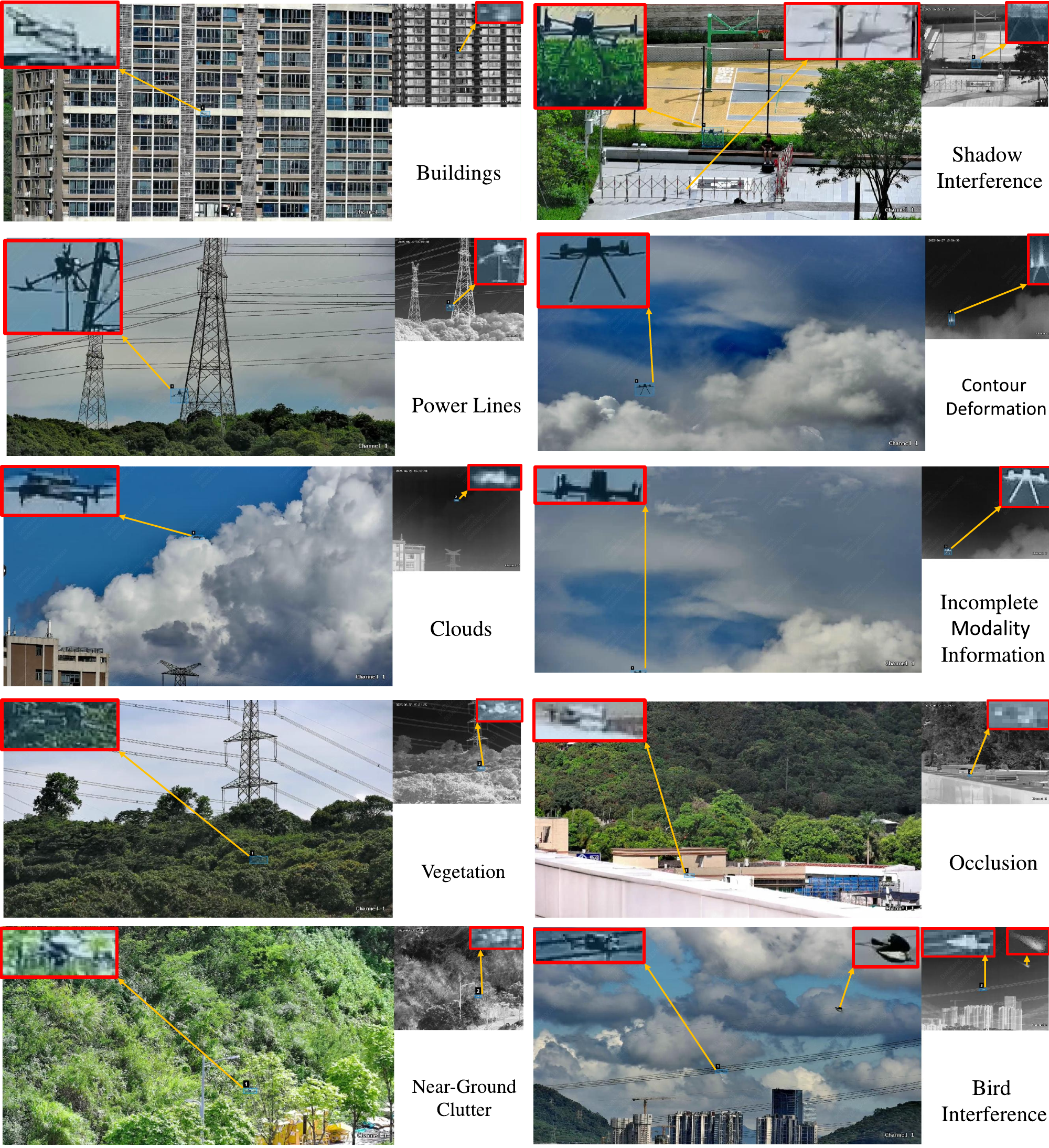}
  \vspace{-4ex}
  \caption{Representative scene categories and challenging attributes in UAVTrack-110k. The left part shows typical low-altitude scenes, while the right part provides local enlarged insets for visualization around UAV targets. These examples illustrate tiny and weakly salient targets, cluttered backgrounds, modality-specific appearance and visibility changes, occlusion, distractors, and spatial mismatch between synchronized RGB and TIR streams.}
  \label{fig:scenes}
  \vspace{-4ex}
\end{figure}
\vspace{-2ex}

\vspace{-0.5ex}
\subsection{Scene Categories and Challenging Attributes}
\vspace{-0.5ex}

Fig.~\ref{fig:scenes} shows the five scene categories and representative challenges. Full-frame examples illustrate tiny targets in Buildings, Vegetation, Power Lines, Near-Ground Clutter, and Clouds, while enlarged regions reveal weak saliency, clutter, and modality-dependent differences in target location, extent, appearance, and context. The benchmark contains synchronized full-frame RGB/TIR streams and independent annotations without pre-cropped patches or enforced alignment.

\begin{figure}[t]
  \centering
  \includegraphics[width=\linewidth]{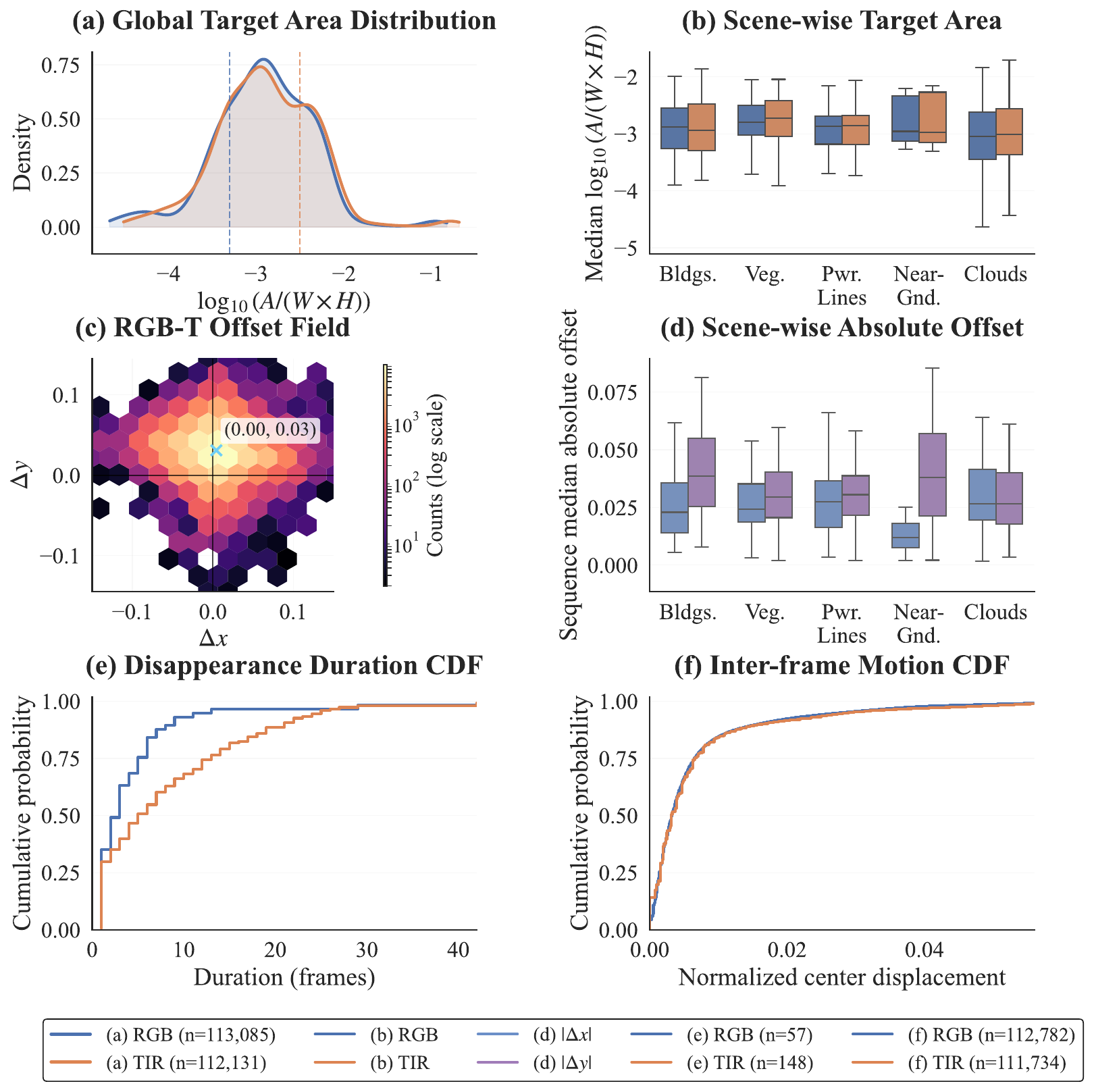}
  \caption{Statistics of UAVTrack-110k. (a) Global normalized target-area distribution. (b) Scene-wise median target area. (c) Object-level normalized RGB-T center-offset field where the offset direction is defined from TIR to RGB. (d) Scene-wise median absolute offsets. (e) CDF of modality-specific disappearance durations. (f) CDF of normalized inter-frame target motion.}
  \label{fig:statistics}
  \vspace{-2ex}
\end{figure}

\vspace{-2ex}
\subsection{Mismatch and Difficulty Statistics}

For a valid target box in modality $m\in\{\mathrm{R},\mathrm{T}\}$ at frame $i$, let
$(c_{x,i}^{m},c_{y,i}^{m})$ and $(w_i^m,h_i^m)$ denote its center and size, and let
$(W^m,H^m)$ denote the image resolution.
We define the normalized target area,
object-level RGB-T offset, offset magnitude, and inter-frame motion as
\begin{equation}
\begin{aligned}
a_i^m &=
\frac{w_i^m h_i^m}{W^mH^m},
\quad
\boldsymbol{\delta}_i=(\Delta x_i,\Delta y_i),
\quad
\rho_i=\|\boldsymbol{\delta}_i\|_2,\\
\Delta x_i &=
\frac{c_{x,i}^{\mathrm{R}}}{W^{\mathrm{R}}}
-
\frac{c_{x,i}^{\mathrm{T}}}{W^{\mathrm{T}}},
\quad
\Delta y_i =
\frac{c_{y,i}^{\mathrm{R}}}{H^{\mathrm{R}}}
-
\frac{c_{y,i}^{\mathrm{T}}}{H^{\mathrm{T}}},\\
d_i^m &=
\left[
\left(
\frac{c_{x,i}^{m}-c_{x,i-1}^{m}}{W^m}
\right)^2
+
\left(
\frac{c_{y,i}^{m}-c_{y,i-1}^{m}}{H^m}
\right)^2
\right]^{1/2}.
\end{aligned}
\label{eq:statistics}
\end{equation}
The offset statistics are computed on synchronized frames where both modalities have valid target boxes, while $a_i^m$ and $d_i^m$ are computed within each modality.

Fig.~\ref{fig:statistics}(a) reports the distribution of $\log_{10}(a_i^m)$ and marks the modality-normalized COCO small-object threshold $32^2/(W^mH^m)$~\cite{DBLP:conf/eccv/LinMBHPRDZ14}.
Together with the scene-wise medians in Fig.~\ref{fig:statistics}(b), it shows that UAVTrack-110k is dominated by tiny UAV targets, whose local appearance is often weak against cluttered low-altitude backgrounds.
The offset field in Fig.~\ref{fig:statistics}(c) and the scene-wise absolute offsets in Fig.~\ref{fig:statistics}(d) show that the RGB and TIR target centers are not point-wise aligned after normalization. 
The offsets exhibit structured and scene-dependent patterns rather
than being uniformly distributed random shifts.
Synthetic translation, cropping, or global warping provides controlled perturbations but does not reproduce the coupled uncertainty of practical dual-sensor acquisition, where parallax, target extent, field of view, and modality-specific visibility can vary jointly~\cite{jiang2021antiuav,DBLP:journals/tiv/SongXWJYM24,drones9100694,xiao2026luart,jin2026pmatrack}.
Fig.~\ref{fig:statistics}(e) and~\ref{fig:statistics}(f) show a heavier TIR disappearance tail but comparable inter-frame motion. Together, the statistics characterize tiny targets, clutter, natural cross-modal mismatch, and modality-specific absence, motivating correspondence-tolerant RGB-T interaction rather than fixed point-wise fusion.

\vspace{-3ex}
\subsection{Evaluation Protocol}

We define three evaluation protocols for UAVTrack-110k: RGB-only, TIR-only, and RGB-T tracking. In the RGB-only and TIR-only protocols, a tracker receives the single-modal video and the first-frame target box in that modality, and its predictions are evaluated against the ground truth of that modality. In the RGB-T protocol, a tracker receives synchronized RGB and TIR streams together with the first-frame boxes. One modality is designated as the output domain, and the predicted boxes are evaluated against the ground truth in that domain. The other modality provides complementary information and can be exploited by the tracker according to its fusion, alignment, or state-update design.

The benchmark does not prescribe internal templates, states, or cross-modal interactions, allowing feature-level, decision-level, local retrieval, or explicit alignment strategies. Although the paired first-frame boxes reveal a coarse object-level offset, it cannot be treated as a fixed sequence-level mapping because projected displacement varies with target depth, viewpoint, pose, scale, visibility, and scene geometry. Online offset estimation or recovery is allowed, but unreliable when either modality becomes occluded, absent, or drifts. For fair online evaluation, no ground-truth box, frame-wise RGB-T offset, dense correspondence, calibration correction, ground-truth reinitialization, future frame, or external detector is supplied after first-frame initialization unless explicitly stated.
In this paper, SGUAF-Track is evaluated in two directional RGB-T settings: TIR$\rightarrow$RGB, where RGB is the output domain and TIR provides auxiliary evidence, and RGB$\rightarrow$TIR, where TIR is the output domain and RGB provides auxiliary evidence.
All formal comparisons use trackers trained directly for the
designated output domain. Cross-domain coordinate mappings are
reported only as diagnostics and are not used for method ranking.

Following Anti-UAV~\cite{jiang2021antiuav}, we use mean state
accuracy (mSA) as the primary metric. For a test set of $N$
sequences, it is defined as
\begin{equation}
\mathrm{mSA}
=
\frac{1}{N}
\sum_{j=1}^{N}
\frac{1}{T_j}
\sum_{t=1}^{T_j}
\left[
\mathrm{IoU}_{j,t}\,
\mathbb{I}(v_{j,t}=1)
+
p_{j,t}\,
\mathbb{I}(v_{j,t}=0)
\right],
\label{eq:msa}
\end{equation}
where $T_j$ is the length of sequence $j$, $v_{j,t}$ is the
ground-truth visibility flag, and $p_{j,t}=1$ when the tracker
predicts target absence, represented by an empty box, and $0$
otherwise. Thus, visible frames are evaluated by bounding-box IoU,
whereas absent frames are evaluated by target-state prediction.

We additionally report Precision@20 and Normalized Precision.
Precision@20 measures the percentage of frames whose center error
is within 20 pixels, while Normalized Precision is the area under
the normalized center-error curve. Since RGB and TIR have different
resolutions and UAV targets are often tiny, we emphasize mSA and
Normalized Precision; Precision@20 is compared only within the
same output domain.

\begin{figure*}[!t]
  \centering
  \includegraphics[width=\textwidth]{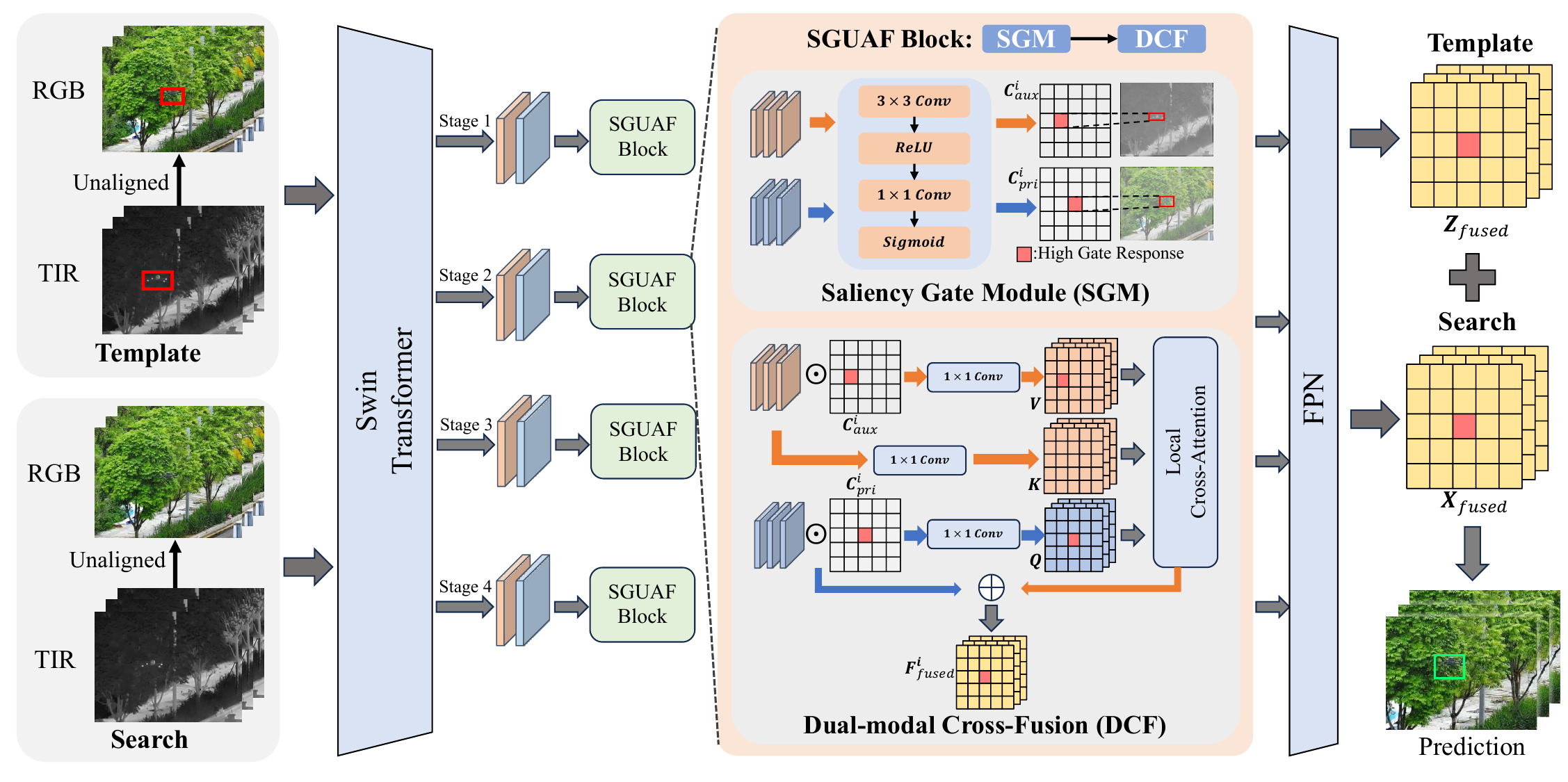}
\caption{Architecture of SGUAF-Track.
Paired RGB-T template and search inputs are processed by a four-stage Swin-T backbone.
The outputs of the four backbone stages are treated as multi-level features.
At feature level $i$, the Saliency Gate Module (SGM) produces primary and auxiliary spatial gates $C_{\mathrm{pri}}^{i}$ and $C_{\mathrm{aux}}^{i}$.
The Dual-Modal Cross-Fusion (DCF) module then retrieves nearby auxiliary evidence through Local Cross-Attention (LCA) and forms the enhanced primary feature $F_{\mathrm{fused}}^{i}$.
The multi-level enhanced features are aggregated separately for the template and search branches by an FPN, yielding $Z_{\mathrm{fused}}$ and $X_{\mathrm{fused}}$. The prediction
stage then follows the SiamDT two-stage RPN, RoI matching, and
R-CNN classification/regression pipeline described in
Eq.~\eqref{eq:head}.}
  \label{fig:architecture}
\vspace{-2ex}
\end{figure*}

\vspace{-1ex}
\section{SGUAF-Track}
\label{sec:method}

\subsection{Problem Setting and Design Rationale}
Let $\mathrm{P}$ and $\mathrm{A}$ denote the designated primary and auxiliary modalities, respectively.
Given the paired first-frame templates
$Z=(Z^{\mathrm{P}},Z^{\mathrm{A}})$ and the paired search inputs
$X_t=(X_t^{\mathrm{P}},X_t^{\mathrm{A}})$ at frame $t$, the tracker
predicts a bounding box in the primary coordinate domain:
\begin{equation}
\widehat B_t^{\mathrm{P}}
=
f_{\theta}^{\mathrm{A}\rightarrow\mathrm{P}}
\!\left(
Z^{\mathrm{P}},Z^{\mathrm{A}},
X_t^{\mathrm{P}},X_t^{\mathrm{A}}
\right).
\label{eq:problem}
\end{equation}

The notation $\mathrm{A}\rightarrow\mathrm{P}$ indicates that the auxiliary modality provides complementary evidence, whereas the primary modality determines the output coordinate domain.
The same architecture can be instantiated as TIR$\rightarrow$RGB or RGB$\rightarrow$TIR by exchanging the two modality roles.
This role exchange is an architectural property and does not imply identical component behavior or numerical symmetry between the two directions.
Here, $A\rightarrow P$ denotes auxiliary-to-primary enhancement,
rather than the prediction direction.

At backbone stage $i$, evidence corresponding to a primary location $u$ may appear at a nearby position $u+\Delta_{b,i}(u)$ in the auxiliary feature map, where $b\in\{z,x\}$ denotes the template or search branch.
The displacement $\Delta_{b,i}(u)$ may vary with the scene, target depth, viewpoint, and frame. Although independent RGB/TIR boxes characterize object-level differences, SGUAF-Track does not use frame-wise offset
or dense correspondence supervision.

Direct point-wise fusion implicitly assumes
$\Delta_{b,i}(u)=0$ and may therefore inject background responses when
the modalities are spatially mismatched. Explicit warping generally
requires an additional geometric model or offset estimator, whereas
unconstrained global cross-attention exposes each tiny-target query to
a large number of distant background tokens. SGUAF-Track consequently
follows three principles: task-driven spatial gating to suppress
locally harmful responses, localized cross-modal retrieval to tolerate
moderate displacement, and primary-guided residual enhancement to
control the contribution of auxiliary information.

\vspace{-2ex}
\subsection{Hierarchical Primary--Auxiliary Architecture}
\vspace{-1ex}
Fig.~\ref{fig:architecture} illustrates the hierarchical primary--auxiliary pipeline. Let $I_z^m=Z^m$ and $I_x^m=X_t^m$ denote the template and search inputs, respectively, where $m\in\{\mathrm{P},\mathrm{A}\}$.
The primary and auxiliary inputs are processed by Swin-T streams with the same four-stage configuration~\cite{liu2021swin}.
For branch $b\in\{z,x\}$ and modality $m$, the backbone outputs four feature levels:
\begin{equation}
\begin{aligned}
\left\{F_{b,m}^{i}\right\}_{i=1}^{4}
&=
\mathcal{E}(I_b^m),\\
F_{b,m}^{i}
&\in
\mathbb{R}^{C_i\times H_{b,i}\times W_{b,i}} .
\end{aligned}
\label{eq:stages}
\end{equation}
Here, $i$ indexes the feature level associated with the $i$-th backbone stage.
The backbone provides four progressively downsampled feature stages, which are used as multi-level representations for cross-modal enhancement and FPN aggregation.
At each feature level, the primary and auxiliary features share the same tensor resolution, although the target need not occupy the same spatial location.

An SGUAF block is applied to each feature level:
\begin{equation}
F_{b,\mathrm{fused}}^{i} = \operatorname{SGUAF}_{i} \!\left( F_{b,\mathrm{P}}^{i}, F_{b,\mathrm{A}}^{i} \right), \qquad i=1,\ldots,4 .
\label{eq:level_fusion}
\end{equation}
The same level-wise operation is applied to the template and search
branches, ensuring that their representations are constructed under
consistent primary--auxiliary semantics.

The enhanced multi-level features are subsequently aggregated by a Feature Pyramid Network (FPN)~\cite{lin2017feature}:
\begin{equation}
\begin{aligned}
Z_{\mathrm{fused}} &= \operatorname{FPN} \!\left( \{F_{z,\mathrm{fused}}^{i}\}_{i=1}^{4} \right),\\ X_{\mathrm{fused}} &= \operatorname{FPN} \!\left( \{F_{x,\mathrm{fused}}^{i}\}_{i=1}^{4} \right).
\end{aligned}
\label{eq:fpn}
\end{equation}
The enhanced features $Z_{\mathrm{fused}}$ and $X_{\mathrm{fused}}$ are subsequently processed by a two-stage Siamese detection architecture. A Region Proposal Network (RPN) first generates initial object proposals. Then, RoIAlign extracts Region of Interest (RoI) features from both the template and search features. An RoI-level similarity matching operation performs fine-grained cross-correlation, after which the R-CNN classification and regression heads produce the final prediction:
\begin{equation}
\label{eq:head}
\begin{array}{@{}l@{\;}c@{\;}l@{}}
F_{Z}^{\mathrm{RoI}}
&=&
\operatorname{RoIAlign}(Z_{\mathrm{fused}}, B_Z),\\
F_{X}^{\mathrm{RoI}}
&=&
\operatorname{RoIAlign}(X_{\mathrm{fused}}, \mathrm{P}_t),\\
R_t
&=&
\operatorname{SimM}(F_{Z}^{\mathrm{RoI}}, F_{X}^{\mathrm{RoI}}),\\
M_t
&=&
h_{\mathrm{rcnn}}(R_t),\\
\widehat B_t^{\mathrm{P}}
&=&
\operatorname{Decode}(M_t),
\end{array}
\end{equation}
where $B_Z$ denotes the target box in the template frame, $\mathcal{P}_t$ is the proposal set produced by the RPN, and
$M_t=(M_t^{\mathrm{cls}},M_t^{\mathrm{box}})$ contains the
second-stage classification and box-regression outputs.

\vspace{-2ex}
\subsection{Task-Driven Saliency Gate Module}
RGB and TIR degradation is often spatially nonuniform.
For example, clouds, low illumination, or background texture may weaken RGB
responses only in part of the image, while thermal crossover,
reflections, and near-ground clutter may locally contaminate TIR
features. A single global modality weight is therefore insufficient
for selectively controlling cross-modal information.

At each branch $b$ and feature level $i$, the Saliency Gate Module (SGM) generates a one-channel spatial gate for modality $m\in\{\mathrm{P},\mathrm{A}\}$:
\begin{equation}
\begin{aligned}
C_{b,m}^{i} &= \sigma\!\left( \psi_{1\times1}^{i} \!\left[ \operatorname{ReLU} \!\left( \psi_{3\times3}^{i}(F_{b,m}^{i}) \right) \right] +\beta_m^{i} \right),\\
\overline F_{b,m}^{i} &= F_{b,m}^{i}\odot C_{b,m}^{i},
\end{aligned}
\label{eq:sgm}
\end{equation}
where $C_{b,m}^{i}\in[0,1]^{1\times H_{b,i}\times W_{b,i}}$, $\psi_{3\times3}^{i}$ and $\psi_{1\times1}^{i}$ denote convolutional operators, $\sigma$ is the sigmoid function, and $\odot$ denotes channel-wise broadcast multiplication.

Here, \emph{saliency} refers to tracking-task relevance rather than generic salient-object supervision.
The gates are trained only through the tracking objective; no saliency masks, modality-quality labels, or confidence targets are required. Consequently, the regions marked as highly confident in Fig.~\ref{fig:architecture} should be interpreted as high gate-response locations rather than externally supervised or calibrated confidence estimates.

The additive gate biases are initialized to zero. This setting places the bias prior at the midpoint of the sigmoid and avoids hard-coding either modality as globally reliable or unreliable.
It is combined with the zero-initialized output projection introduced in Eq.~\eqref{eq:residual}, so the auxiliary residual contribution starts from zero while the primary pathway remains active during early optimization.

\vspace{-2ex}
\subsection{Dual-Modal Cross-Fusion under Uncertain Correspondence}
The Dual-Modal Cross-Fusion (DCF) module treats the auxiliary feature map as a local spatial dictionary.
It uses Local Cross-Attention (LCA) to retrieve auxiliary evidence near each primary position
without explicitly predicting a geometric transformation.

For clarity, branch and level indices are omitted temporarily.
Following the pathways shown in Fig.~\ref{fig:architecture}, the query, key, and value tensors are constructed asymmetrically:
\begin{equation}
Q=\phi_q(\overline F^{\mathrm{P}}),\quad
K=\phi_k(F^{\mathrm{A}}),\quad
V=\phi_v(\overline F^{\mathrm{A}}),
\label{eq:qkv}
\end{equation}
where $\phi_q$, $\phi_k$, and $\phi_v$ are learnable $1\times1$ projections.
The primary gate modulates $Q$, limiting retrieval initiated by locally unreliable primary responses.
The auxiliary gate modulates $V$, controlling which auxiliary content is injected into the primary representation.
In contrast, $K$ is constructed from the ungated auxiliary feature, preserving a complete spatial dictionary even when the auxiliary gate is imperfect.

After flattening the spatial dimensions, $Q,K,V\in\mathbb{R}^{N_{b,i}\times D_i}$, where $N_{b,i}=H_{b,i}W_{b,i}$ and $D_i$ is the projected feature dimension.
For a primary position $u$  and auxiliary candidate positions $v\in\mathcal{N}_k(u)$, LCA computes only within a $k\times k$ neighborhood $\mathcal{N}_k(u)$ in the auxiliary feature map:
\begin{equation}
\label{eq:lca}
\begin{array}{@{}l@{\;}c@{\;}l@{}}e_{uv}^{b,i} &=& \dfrac{Q_uK_v^{\top}}{\sqrt{D_i}} + r_{v-u}^{i}, \quad v\in\mathcal{N}_k(u),\\[5pt]
\alpha_{uv}^{b,i} &=& \operatorname{softmax}_{v\in\mathcal{N}_k(u)} \!\left(e_{uv}^{b,i}\right),\\[5pt]
\widehat F_{b}^{i}(u) &=& \displaystyle\sum_{v\in\mathcal{N}_k(u)} \alpha_{uv}^{b,i}V_v .
\end{array}
\end{equation}
Here, $r_{v-u}^{i}$ is a learnable relative-position bias.
The attention weights describe content-dependent soft correspondence within the local support, and $\widehat F_b^i$ denotes the retrieved auxiliary evidence.
It is not a registered feature map and does not recover geometric warping or pixel-level correspondence.

The local support balances correspondence tolerance and background suppression.
When $k=1$, Eq.~\eqref{eq:lca} reduces to point-wise cross-modal interaction and cannot search for spatially displaced evidence.
A full-map neighborhood, by contrast, becomes global cross-attention and includes many distant background tokens.
For $N_{b,i}$ feature tokens, LCA requires $\mathcal{O}(N_{b,i}k^2D_i)$ computation and $\mathcal{O}(N_{b,i}k^2)$ attention memory, compared with $\mathcal{O}(N_{b,i}^2D_i)$ and $\mathcal{O}(N_{b,i}^2)$ for global interaction.

We use a fixed $3\times3$ neighborhood at all four feature levels.
Although the feature-space window remains unchanged, its effective image-space support increases as the feature resolution decreases.
The shallow levels therefore retain relatively fine local evidence, whereas the deeper levels search over a broader image region using
more semantic features.

\vspace{-2ex}
\subsection{Gated Residual Enhancement and Optimization}
The locally retrieved auxiliary evidence is injected into the gated primary feature through a residual pathway:
\begin{equation}
F_{b,\mathrm{fused}}^{i} = \overline F_{b,\mathrm{P}}^{i} + \psi_{\mathrm{out}}^{i} \!\left( \widehat F_b^{i} \right),
\label{eq:residual}
\end{equation}
where $\psi_{\mathrm{out}}^{i}$ is a learnable output projection whose parameters are initialized to zero.
This formulation is consistent with the addition operation shown at the bottom of the DCF block in Fig.~\ref{fig:architecture}.
The primary feature provides the main representation, while the retrieved auxiliary feature acts as a learnable residual correction.

Zero initialization makes the cross-modal residual term vanish at the beginning of training.
The network must therefore learn a nonzero auxiliary contribution through gradients from the tracking loss.
This initialization reduces early interference from randomly initialized cross-modal interactions.
It does not imply exact preservation of the original ungated primary magnitude, since the primary feature is also modulated by $C_{b,\mathrm{P}}^{i}$.

SGUAF-Track is optimized end-to-end using the standard classification and box-regression objectives:
\begin{equation}
\mathcal{L} = \mathcal{L}_{\mathrm{cls}} + \mathcal{L}_{\mathrm{reg}},
\label{eq:loss}
\end{equation}
where $\mathcal{L}_{\mathrm{cls}}$ and $\mathcal{L}_{\mathrm{reg}}$ aggregate the classification and regression terms from both the proposal and refinement stages.
SGM and DCF are supervised only through this tracking objective.

\begin{table*}[!t]
\centering
\caption{
Tracking results and output-domain diagnostics.
(a) Native-domain results on UAVTrack-110k.
(b) mSA-based output-domain diagnostics on UAVTrack-110k.
(c) Additional Anti-UAV results under Protocols II and III.
Bold and underlined values in (a) denote the best and second-best
results within each output domain, respectively.
}
\label{tab:main_results}

\footnotesize
\setlength{\tabcolsep}{3.1pt}
\renewcommand{\arraystretch}{0.98}

\begin{tabular*}{\linewidth}{
@{\extracolsep{\fill}}
l c ccc ccc
@{}
}
\toprule
\multicolumn{8}{c}{
\textit{(a) Native-domain tracking results on UAVTrack-110k}
} \\
\midrule

& &
\multicolumn{3}{c}{\textbf{RGB Output}} &
\multicolumn{3}{c}{\textbf{TIR Output}} \\
\cmidrule(lr){3-5}
\cmidrule(lr){6-8}

\textbf{Method}
& \textbf{Input}
& \textbf{mSA}
& \textbf{Prec.@20}
& \textbf{NormP}
& \textbf{mSA}
& \textbf{Prec.@20}
& \textbf{NormP} \\
\midrule

SiamFC~\cite{bertinetto2016fully}
& Single
& 0.401 & 0.552 & 0.461
& 0.448 & 0.616 & 0.498 \\

SiamRPN++~\cite{li2019siamrpn++}
& Single
& 0.472 & 0.601 & 0.481
& 0.244 & 0.373 & 0.217 \\

SiamBAN~\cite{siamban}
& Single
& 0.209 & 0.269 & 0.208
& 0.253 & 0.351 & 0.226 \\

AsymTrack~\cite{asymtrack}
& Single
& 0.685 & 0.841 & 0.733
& \second{0.646} & \best{0.894} & \second{0.700} \\

SiamDT~\cite{huang2024antiuav410}
& Single
& \second{0.716} & \second{0.869} & \second{0.762}
& 0.631 & 0.796 & 0.675 \\

\midrule

FMTrack~\cite{fmtrack2025}
& RGB+TIR
& 0.465 & 0.576 & 0.538
& 0.531 & 0.755 & 0.670 \\

QSTNet~\cite{qstnet2026}
& RGB+TIR
& 0.436 & 0.538 & 0.479
& 0.486 & 0.651 & 0.583 \\

TUMFNet~\cite{tumfnet2025}
& RGB+TIR
& 0.499 & 0.614 & 0.581
& 0.476 & 0.641 & 0.573 \\

\textbf{SGUAF-Track}
& \textbf{RGB+TIR}
& \best{0.741} & \best{0.895} & \best{0.787}
& \best{0.674} & \second{0.836} & \best{0.710} \\

\bottomrule
\end{tabular*}

\vspace{0.25ex}

{\scriptsize
\setlength{\tabcolsep}{1.7pt}
\renewcommand{\arraystretch}{0.92}

\begin{tabular*}{\linewidth}{
@{\extracolsep{\fill}}
l cccc cccc
@{}
}
\toprule
\multicolumn{9}{c}{
\textit{(b) Output-domain diagnostics on UAVTrack-110k (mSA)}
} \\
\midrule

&
\multicolumn{4}{c}{\textbf{RGB Output Diagnostics}} &
\multicolumn{4}{c}{\textbf{TIR Output Diagnostics}} \\
\cmidrule(lr){2-5}
\cmidrule(lr){6-9}

\textbf{Method}
& \textbf{Native}
& \textbf{GT-Aff.}
& \textbf{Init}
& \textbf{Cross-Dom.}
& \textbf{Native}
& \textbf{GT-Aff.}
& \textbf{Init}
& \textbf{No-map} \\
\midrule

FMTrack
& 0.4647
& 0.4544
& 0.2051
& 0.0684
& 0.5310
& 0.3740
& 0.1996
& 0.0035 \\

QSTNet
& 0.4363
& 0.4191
& 0.1935
& 0.0622
& 0.4862
& 0.3527
& 0.1912
& 0.0075 \\

TUMFNet
& 0.4986
& 0.4065
& 0.1935
& 0.0454
& 0.4757
& 0.3980
& 0.2003
& 0.0024 \\

\bottomrule
\end{tabular*}
}

\vspace{0.25ex}

{\scriptsize
\setlength{\tabcolsep}{1.45pt}
\renewcommand{\arraystretch}{0.91}

\begin{tabular*}{\linewidth}{
@{\extracolsep{\fill}}
l c c ccc ccc
@{}
}
\toprule
\multicolumn{9}{c}{
\textit{(c) Additional evaluation on Anti-UAV}
} \\
\midrule

& & &
\multicolumn{3}{c}{\textbf{RGB Output}} &
\multicolumn{3}{c}{\textbf{TIR Output}} \\
\cmidrule(lr){4-6}
\cmidrule(lr){7-9}

\textbf{Method}
& \textbf{Input}
& \textbf{Prot.}
& \textbf{mSA}
& \textbf{Prec.@20}
& \textbf{NormP}
& \textbf{mSA}
& \textbf{Prec.@20}
& \textbf{NormP} \\
\midrule

SiamSRT~\cite{huang2024siamsrt}
& TIR
& II
& \na & \na & \na
& 0.716 & \na & \na \\

SiamSTA+CDCF~\cite{chen2022siamsta}
& TIR
& II
& \na & \na & \na
& 0.683 & \na & \na \\

STFTrack~\cite{xie2023stftrack}
& TIR
& II
& \na & \na & \na
& 0.677 & 0.912 & \na \\

DFSC~\cite{jiang2021antiuav}
& RGB/TIR
& II
& 0.698 & 0.939 & \na
& 0.660 & 0.878 & \na \\

SiamFusion~\cite{zhang2023siamfusion}
& RGB+TIR
& III
& 0.607 & \na & \na
& 0.661 & \na & \na \\

\textbf{SGUAF-Track}
& \textbf{RGB+TIR}
& III
& 0.741 & 0.922 & 0.809
& 0.711 & 0.924 & 0.789 \\

\bottomrule
\end{tabular*}
}

\vspace{0.10ex}

\parbox{0.99\linewidth}{
\scriptsize
\textit{Note:}
Panel (a) reports native-domain results, where Precision@20 is
compared only within each output domain. All trackers in (b) use
paired RGB+TIR inputs; GT-Aff. and Init use all paired annotations
and first-frame boxes, respectively. Cross-Dom. evaluates a model
trained in one output domain under the other output pipeline,
whereas No-map directly compares predictions without coordinate
conversion. These diagnostic results are excluded from ranking.
Protocol II is single-modal and Protocol III uses paired RGB-T
inputs. ``--'' denotes unavailable results.
}

\vspace{-0.8ex}
\end{table*}

\vspace{-2ex}
\section{Experiments}

\label{sec:experiments}

\subsection{Experimental Setup}
\label{sec:experimental_setup}

Unless otherwise stated, all trackers are evaluated on the 50 paired test sequences of
UAVTrack-110k using the protocols defined in
Section~\ref{sec:benchmark}. In the RGB-T setting, we evaluate two
direction-specific primary--auxiliary instantiations.
TIR$\rightarrow$RGB predicts and evaluates target boxes in the RGB
coordinate domain, whereas RGB$\rightarrow$TIR predicts and evaluates
target boxes in the TIR coordinate domain. The two directions use the
same architecture but are trained and evaluated separately.

The controlled comparison is constructed from SiamDT and SGUAF-Track
using the same Swin-T backbone, UAVTrack-110k split, FPN, prediction
head, loss functions, and evaluation protocol. Removing the auxiliary
stream produces the primary-only SiamDT baseline. Direct Feature
Addition performs element-wise fusion at the same four feature stages
used by SGUAF while retaining the same FPN and prediction head. The
SGM-only and LCA-only variants retain one of the two proposed
components, respectively.

The SGUAF-Track backbone is initialized from Cascade Mask R-CNN Swin-T
weights~\cite{cai2018cascade,he2017mask}. SGUAF-Track and its
controlled variants are fine-tuned for 12 epochs using SGD with
momentum 0.9, weight decay $10^{-4}$, and an initial learning rate of
0.002.
To isolate architectural improvements from gains caused by a longer optimization schedule, the primary-only SiamDT baseline, SGUAF-Track, and all controlled variants follow the same 12-epoch training schedule inherited from SiamDT.
We employ a 500-iteration linear warm-up and decay the learning
rate at epochs 8 and 11. SGUAF is applied to the four backbone feature
stages with a default local window of $k=3$, zero gate biases, and
zero-initialized output projections. The remaining template/search
sampling and prediction-head settings follow SiamDT. No
Hanning-window constraint or additional scale penalty is used.

All experiments are conducted on one NVIDIA RTX 3090. Throughput is
measured with batch size 1 and includes image preprocessing and model
inference.

For FMTrack~\cite{fmtrack2025}, QSTNet~\cite{qstnet2026}, and
TUMFNet~\cite{tumfnet2025}, we use their public implementations
initialized with MAE-pretrained ViT-Base weights
~\cite{he2022masked}. RGB and TIR are resized to the designated
output frame and concatenated as a six-channel input; each tracker
is trained separately with the corresponding native-domain
annotations. For TIR output, RGB is resized to $640\times512$;
for RGB output, TIR is resized to RGB, while training frames and
boxes are jointly downsampled to $960\times540$ for efficiency.
All trackers operate on target-centered search crops (factor $4.0$)
resized to a fixed $256\times256$ input. Testing applies the same
crop-resize pipeline to native $1920\times1080$ RGB frames and
maps predictions back through the crop resize factor, introducing
neither a network-input resolution shift nor cross-domain
post-processing. No registration, calibration correction, or
frame-wise offset supervision is used. Because architectures and
optimization recipes differ, these methods provide benchmark-adapted
rather than controlled same-backbone comparisons.

We further examine whether a model trained in one output domain can
be converted to the other without native retraining. For TIR-trained
models, we evaluate: (i) a per-sequence GT-assisted global-affine mapping
fitted from all available paired visible-frame annotations, (ii) a translation-and-scale
mapping estimated only from the paired first-frame boxes, and
(iii) direct cross-domain inference under the
RGB-output preprocessing and evaluation pipeline without native
RGB-domain training. Although the network still receives fixed
$256\times256$ search crops in the third setting, the output-domain
supervision, modality-resizing direction, and coordinate geometry
differ from training. For RGB-trained models, we analogously report
affine and first-frame mappings to TIR, together with a no-mapping
cross-coordinate comparison. These variants are evaluated with mSA
only and are used for diagnostic analysis rather than formal ranking.

We independently train SGUAF-Track on the official 160-pair Anti-UAV training split and evaluate it on the independent 91-pair test split~\cite{jiang2021antiuav}; no data, model, or parameter is transferred from UAVTrack-110k. Following Protocol III, paired RGB-T inputs are used to train two direction-specific models evaluated against the RGB and TIR annotations, respectively. 
The same mSA definition is used, and published Protocol-II/III results trained or fine-tuned on Anti-UAV are included as contextual references in Table~\ref{tab:main_results}(c).

\vspace{-2ex}
\subsection{Experimental Comparison}
\label{sec:experimental_comparison}

As shown in Table~\ref{tab:main_results}(a), SGUAF-Track improves the
controlled SiamDT baseline from 0.716 to 0.741 in RGB-output mSA,
from 0.869 to 0.895 in Precision@20, and from 0.762 to 0.787 in
Normalized Precision. The corresponding absolute gains are 0.025,
0.026, and 0.025.

Under TIR-output evaluation, SGUAF-Track improves SiamDT from 0.631
to 0.674 in mSA, from 0.796 to 0.836 in Precision@20, and from
0.675 to 0.710 in Normalized Precision. The corresponding gains are
0.043, 0.040, and 0.035. The improvements in both output domains
demonstrate that the primary--auxiliary design is effective for both
direction-specific instantiations.

Paired sequence-level analysis confirms improvements in both
directions. Mean mSA gains are 0.0254 for
TIR$\rightarrow$RGB (95\% CI $[0.0130,0.0390]$) and 0.0432
for RGB$\rightarrow$TIR ($[0.0247,0.0643]$); both yield
$p_{\mathrm{perm}}<10^{-4}$ and 40/0/10 wins/ties/losses. The confidence intervals and $p$-values are computed using
10,000 paired bootstrap resamples and 10,000 paired sign-flip
permutations, respectively.

Compared with AsymTrack in the TIR domain, SGUAF-Track gains 0.028 in mSA and 0.010 in Normalized Precision, but has lower Precision@20 ($0.836$ versus $0.894$). Thus, SGUAF-Track provides higher state-aware accuracy and
scale-normalized localization, whereas AsymTrack places more
predictions within the fixed 20-pixel threshold.

Table~\ref{tab:main_results}(a) compares SGUAF-Track with
RGB-T trackers independently optimized for the designated output
domain. Under native TIR-output evaluation, SGUAF-Track improves
over FMTrack by 0.143/0.081/0.040 in
mSA/Precision@20/Normalized Precision. The corresponding gains
over QSTNet and TUMFNet are 0.188/0.185/0.127 and
0.198/0.195/0.137, respectively.

Under native RGB-output evaluation, SGUAF-Track improves over
FMTrack, QSTNet, and TUMFNet by
0.276/0.319/0.249, 0.305/0.357/0.308, and
0.242/0.281/0.206, respectively. Among the benchmark-adapted
trackers, FMTrack performs best under TIR output, whereas TUMFNet
performs best under RGB output. This ranking reversal indicates
that output-domain optimization interacts with tracker design and
that performance in one output domain should not be used as a
proxy for the other.

Table~\ref{tab:main_results}(b) examines whether predictions in
one output domain can be converted to the other through post-hoc
mapping or direct cross-domain inference. Native RGB-domain
training achieves mSA scores of 0.4647/0.4363/0.4986 for
FMTrack/QSTNet/TUMFNet, substantially exceeding first-frame
mapping (0.2051/0.1935/0.1935) and direct cross-domain
inference (0.0684/0.0622/0.0454). Since all settings provide
fixed $256\times256$ search crops to the network, the latter gap
is not attributable to a change in network input size. Instead, it
shows the importance of adapting the model to the designated
output-domain supervision, modality-resizing direction, and
coordinate geometry.

Native RGB-domain training also exceeds the GT-assisted
global-affine diagnostic (0.4544/0.4191/0.4065) by
0.0103/0.0172/0.0921, despite the latter using all available
paired test annotations. The consistent advantage across the three
architectures suggests that native output-domain optimization
captures factors beyond a single global geometric transformation.

Under the official Protocol-III setting in
Table~\ref{tab:main_results}(c), SGUAF-Track obtains RGB/TIR
mSA scores of 0.741/0.711. Compared with the multimodal
SiamFusion, the corresponding gains are 0.134/0.050.
SGUAF-Track further achieves Precision@20 scores of
0.922/0.924 and Normalized Precision scores of 0.809/0.789
for RGB/TIR output. For context, SiamSRT retains a slightly
higher TIR mSA of 0.716, while DFSC attains a higher RGB
Precision@20 of 0.939. Since Protocol II and III differ in
modality settings, only SiamFusion provides a direct multimodal
comparison. These results show that the architecture can also be
independently optimized on another public unaligned RGB-T
anti-UAV benchmark.

\begin{table}[!t]
\centering
\caption{Complexity and throughput on one RTX 3090 (batch size 1; preprocessing included).}
\vspace{-2ex}
\label{tab:efficiency}
\footnotesize
\setlength{\tabcolsep}{3.7pt}
\renewcommand{\arraystretch}{1.05}

\begin{tabular}{lrrrr}
\toprule
\textbf{Method}
& \textbf{Params}
& \textbf{FLOPs}
& \textbf{FPS$_{\mathrm{RGB}}$}
& \textbf{FPS$_{\mathrm{TIR}}$} \\
\midrule

SiamDT
& 62.36M & 160.20G & 7.5 & 8.7 \\

SGUAF-Track
& 69.00M & 240.46G & 5.5 & 6.7 \\

\bottomrule
\end{tabular}
\vspace{-2ex}
\end{table}

Table~\ref{tab:efficiency} shows that SGUAF-Track introduces
moderate computational overhead over SiamDT due to the additional
dual-stream enhancement modules. The current model prioritizes
alignment robustness over real-time speed.

\vspace{-3ex}
\subsection{Ablation Studies}

\label{sec:ablation}

\begin{table}[!t]
\centering
\caption{Component ablation under identical training and evaluation
settings in the RGB- and TIR-output settings.}
\vspace{-2ex}
\label{tab:controlled_fusion}
\footnotesize
\setlength{\tabcolsep}{4.0pt}
\renewcommand{\arraystretch}{1.06}
\begin{tabular}{lccccc}
\toprule
 & & & & \multicolumn{2}{c}{\textbf{mSA}} \\
\cmidrule(lr){5-6}
\textbf{Variant}
& \textbf{Gate}
& \textbf{Retrieval}
& \textbf{Window}
& \textbf{RGB}
& \textbf{TIR} \\
\midrule
Primary-only     & --     & --     & --         & 0.716 & 0.631 \\
Direct Addition  & --     & --     & --         & 0.538 & 0.532 \\
SGM only         & \cmark & --     & --         & 0.725 & 0.639 \\
LCA only         & --     & \cmark & $3\times3$ & 0.725 & 0.603 \\
SGUAF-pointwise  & \cmark & \cmark & $1\times1$ & 0.732 & 0.652 \\
\textbf{Full SGUAF} & \cmark & \cmark & $3\times3$ & \best{0.741} & \best{0.674} \\
\bottomrule
\end{tabular}
\vspace{-2ex}
\end{table}

Table~\ref{tab:controlled_fusion} reports component ablations in both output directions. Direct Addition lowers mSA from 0.716 to 0.538 (RGB) and from 0.631 to 0.532 (TIR), confirming that unaligned element-wise fusion is harmful in either direction. SGM-only yields small consistent gains ($+0.009$/$+0.008$), whereas LCA-only is direction-dependent: approximately neutral for RGB output ($+0.009$) but 0.028 below the primary-only baseline for TIR output. 
The full model exceeds LCA-only by 0.016 for RGB output and
0.071 for TIR output. Thus, gating and retrieval are complementary
in the RGB-output setting, while reliability gating appears
necessary for retrieval to be beneficial in the TIR-output setting.
A plausible explanation is that RGB auxiliary features contain
richer structured background responses from buildings, power lines,
and vegetation, making ungated retrieval more vulnerable to
distractor injection. TIR auxiliary responses are often sparser,
although they may degrade under thermal crossover or reflection.
This interpretation is consistent with the larger full-model gain
in the TIR-output direction and the scene-wise improvements in
Near-Ground Clutter and Vegetation, but a direct attention-error
analysis would be required to establish the precise cause.

Additional hyperparameter studies show that a local $3\times3$
window and neutral gate initialization provide the best balance
between correspondence tolerance and noise suppression.

\vspace{-2ex}

\subsection{Qualitative Analysis and Limitations}
\label{sec:qualitative}

\begin{figure}[!t]
  \centering
  \includegraphics[width=\linewidth]{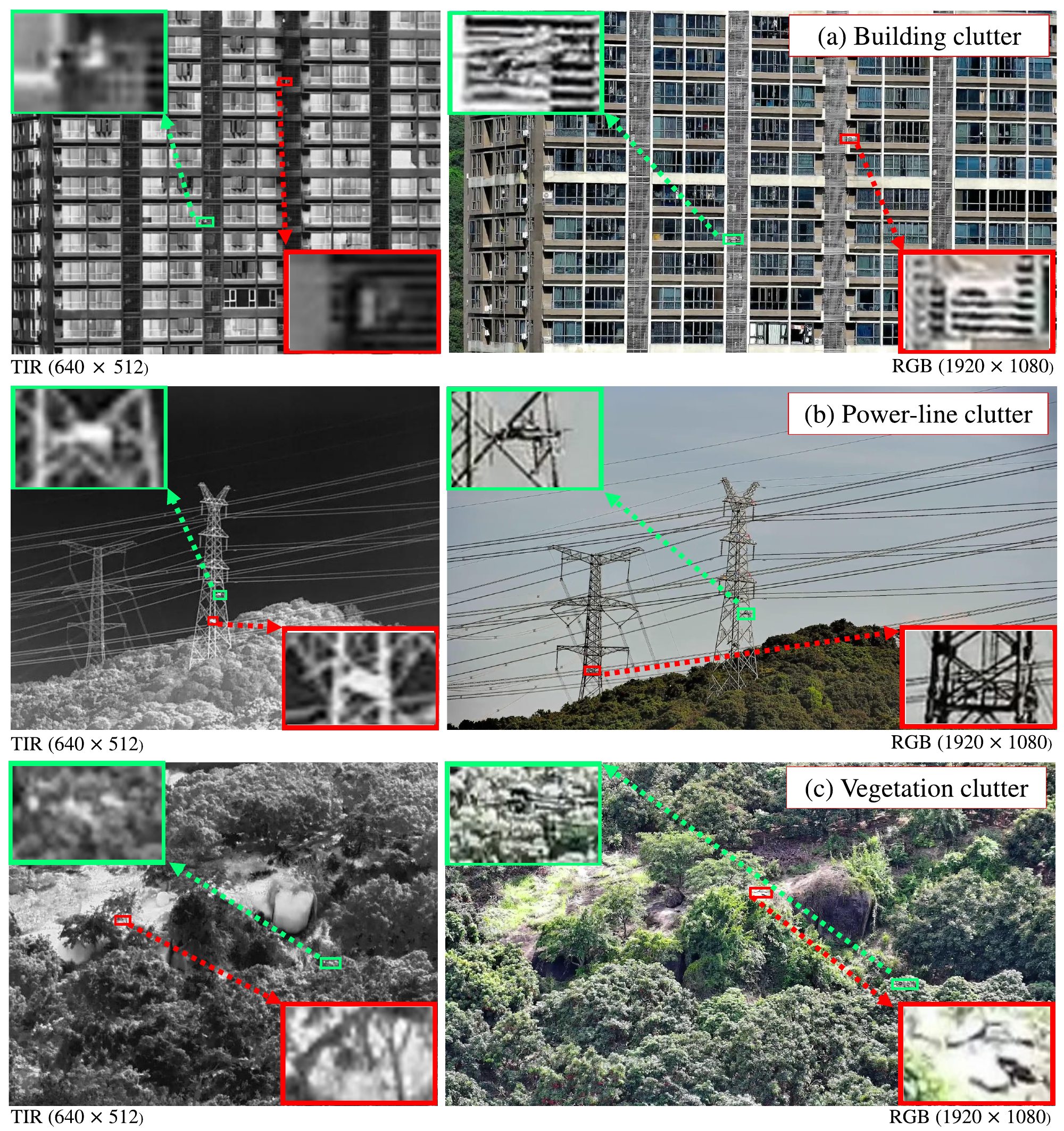}
  \caption{Qualitative comparison on challenging cases. Red boxes
  denote SiamDT predictions and green boxes denote SGUAF-Track
  predictions. The examples include repetitive building textures,
  tower/wire clutter, and dense vegetation.}
  \label{fig:qualitative}
  \vspace{-4ex}
\end{figure}

Fig.~\ref{fig:qualitative} shows that SiamDT more often drifts to similar building, tower/wire, and vegetation patterns, whereas SGUAF-Track maintains more stable UAV localization.

\vspace{-2ex}
\section{Conclusion}
\label{sec:conclusion}

This paper introduces UAVTrack-110k, a fixed-ground RGB-T
anti-UAV benchmark with independent RGB/TIR annotations and
native output-domain evaluation protocols. We further propose
SGUAF-Track, which combines task-driven gating, local
cross-attention, and zero-initialized residual enhancement without
explicit registration or offset supervision. SGUAF-Track improves
mSA over SiamDT by 0.025 and 0.043 in RGB and TIR outputs.
Output-domain diagnostics show that fixed mappings cannot replace
native optimization. Extensive evaluations, including ablations,
significance tests, efficiency analysis, and Anti-UAV validation,
support the formulation.

\vspace{-4ex}
\begingroup
\sloppy
\bibliographystyle{IEEEtran}
\bibliography{references}
\endgroup

\end{document}